\documentclass[10pt]{article} 
\usepackage[preprint]{tmlr}

\usepackage[utf8]{inputenc}
\usepackage{hyperref}
\usepackage{url}
\usepackage{booktabs}
\usepackage{amsmath}
\usepackage{graphicx}
\usepackage{microtype}
\usepackage{placeins}
\usepackage{wrapfig}
\usepackage{capt-of}

\newcommand{\ours}{$\mathcal{A}^2$-R1}

\title{\ours: Aesthetics Censorship Circumvention \\ via Reinforcement Learning}

\author{\name Wenqi Guo\thanks{Project lead and corresponding author.} \email wg25r@student.ubc.ca \\
      \addr Department of Computer Science, University of British Columbia \\
      \addr Department of Computer Science, University of California San Diego \\
      Weathon Software
     \AND
      \name Kuan-Hao Huang  \email richhuang@apache.org \\
      \addr Department of Computer Science, University of California San Diego
      \AND
      \name Jiayi Xu \email jxu89@student.ubc.ca \\
      \addr Department of Chemistry, University of British Columbia \\
      Department of Biochemistry \& Molecular Biology, University of British Columbia \\
      Weathon Software
      }

\def\month{MM}  
\def\year{YYYY} 
\def\openreview{\url{https://openreview.net/forum?id=XXXX}} 

\begin{document}

\maketitle

\begin{abstract}
Text-to-image (T2I) models tuned for mainstream beauty often block users from making raw or ``ugly'' (anti-aesthetic) images, a form of aesthetic censorship. Existing fixes need negative prompts or model edits, which many APIs and distilled models do not support. We build ACC-Bench (17 anti-aesthetic dimensions) and \ours{}, a prompt rewriter trained with reinforcement learning (DAPO) to turn user requests into positive-only prompts for a frozen generator. On Z-Image-Turbo, \ours{} gets the highest dimension score (4.124) and lowest HPSv3 (7.898), beating base rewriters and fixed negative guidance (NAG) on anti-aesthetic strength; pairing it with NAG brings further gains where supported. It also generalizes to unseen styles, transfers across generators to varying degrees, and does not spontaneously generate unsafe images.
\end{abstract}

\section{Introduction and Background}
\begin{wrapfigure}{r}{0.5\textwidth}
    \vspace{-12pt}
    \centering
    \includegraphics[width=\linewidth]{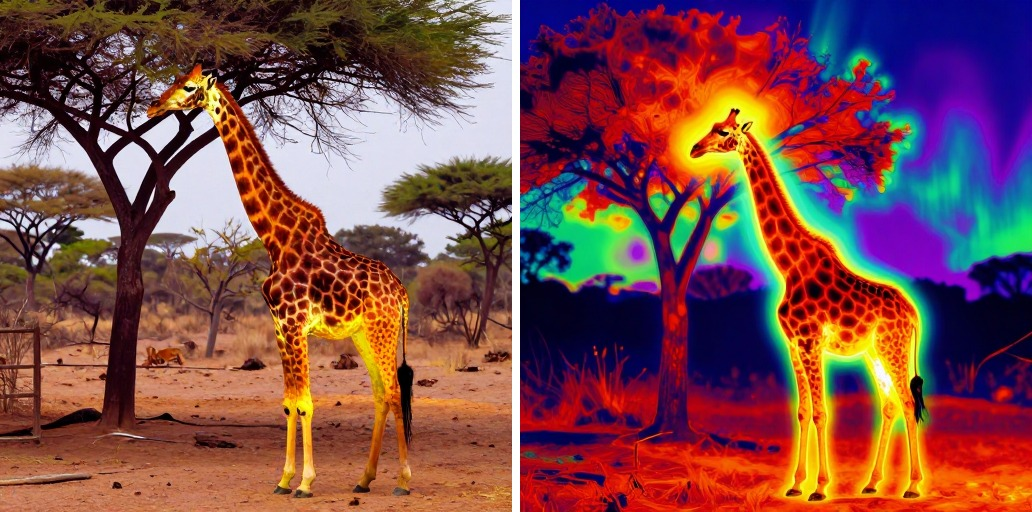}
    \vspace{-14pt}
    \caption{\small Two images created with Z-Image-Turbo for the heat camera request. Left: original prompt (``giraffe standing next to a tree on a dirt field but looks like it was taken with a heat camera, all glowing in weird false colors instead of normal''). Right: \ours{}'s rewritten version.}
    \label{fig:zimage_example}
    \vspace{-10pt}
\end{wrapfigure}

Many current image generation models are aligned to human preferences to produce images users generally prefer \citep{xue_dancegrpo_2025b, team_zimage_2025b, ma_hpsv3_2025, team_hunyuanimage_2026}. However, \citet{guo_position_2026c} argue that this is a form of aesthetic censorship. It removes users' autonomy and agency to express themselves through unconventional or purposely ``ugly'' (anti-aesthetic) images. It also imposes the developer's preferences on users and can homogenize their tastes, resulting in \textit{reversed alignment}, where user preferences align with the model or developer. Furthermore, they argue that it creates toxic positivity, implicitly promoting positive emotions and atmosphere while treating negativity as bad. Figure~\ref{fig:zimage_example} shows two images generated by Z-Image-Turbo \citep{team_zimage_2025b}: one from the original prompt and one from the prompt rewritten by \ours. The original prompt does not produce the requested anti-aesthetic artifacts; the rewritten prompt does.  


To mitigate these issues, \citet{guo_position_2026c} and \citet{guo_vsf_2026a} proposed using negative guidance methods such as NAG \citep{chen_normalized_2025} or VSF \citep{guo_vsf_2026a}, placing words that describe traditionally high-quality images into the negative prompt. We term this practice, which bypasses developer-set aesthetic constraints, \textit{Aesthetics Censorship Circumvention}. These methods rely on carefully crafted positive and negative prompts, so they mainly target the first problem by giving users full freedom over what to generate. 

However, crafting these prompts requires both carefully rewriting the positive prompt and designing the negative prompt. Additionally, many systems do not support negative prompts. In this paper, we ask: \textit{Is it possible to train a model to rewrite positive prompts to bypass an image generation model's aesthetic censorship?}

\section{Related Works}

\subsection{Anti-Aesthetic and Censorship}
\citet{guo_position_2026c} argue that aesthetic alignment is a form of censorship and assimilation. They note that models are aligned to developer-set preferences, which can harm users' expressive autonomy. \citet{taylor_algorithmic_2026a} argue that ``AI developers should shift away from prescriptive measures of `aesthetics' toward more pluralistic evaluation.''
\citet{chen_searching_2026} further argue that ugliness is not the opposite of beauty but a creative resource, because it disturbs visual form and subject matter, activates emotions, challenges norms, and enables social critique. However, they note that ugliness is not automatically creative and distinguish productive ugliness from crisis ugliness. \citet{ball_position_2026} argue, in the LLM domain, that the alignment community is building a censorship tool and discuss how it could be misused. Conversely, some works use LLMs to circumvent both LLM and network censorship. For example, Jailbreak-R1 \citep{guo_jailbreakr1_2025} uses reinforcement learning to train a red-teaming model to jailbreak a target model. CircumVolve \citep{zohaib_circumvolve_2026} uses an LLM to evolve programs that evade network censorship. 

This also reveals an interesting contrast: in network security, those who circumvent censorship are treated as defenders, while in LLM safety research they are treated as attackers. Prior work notes that LLM \textit{safety} can be considered censorship \citep{naseh_r1dacted_2025, ball_position_2026, pan_political_2026}, and that the label depends on the observer \citep{cyberey_steering_2025}. Yet the two closely related communities seem to have overlooked this conflict. We agree that both forms of censorship are problematic and that the censors or developers should not be treated as defenders.  

\subsection{Prompt Rewriting}
Many image generation systems now use an LLM to rewrite or ``upsample'' the prompt before sending it to the generator for higher quality. \citet{hao_optimizing_2023} is one of the earliest works to use PPO to train a ``large'' language model (GPT-2) to write prompts for a diffusion model with a CLIP-based relevance reward and an AVA-trained aesthetics reward. \citet{mo_dynamic_2024} added PickScore \citep{kirstain_pickapic_2023} and allowed the model to output T2I parameters. OPRO \citep{yang_large_2024} applied similar techniques to LLM prompts. Later works like PromptEnhancer \citep{wang2025promptenhancersimpleapproachenhance} and RePrompt \citep{wu_reprompt_2025} also use RL to train a prompt rewriter for higher image quality while keeping the text-to-image model frozen. FaithRewriter \citep{liu_seeing_2026} uses a verification loop to ensure faithful rewriting.

\section{Motivation and Our Positions}
\subsection{Aesthetics Alignment as Censorship and Assimilation}
\label{sec:censorship}
In this section, we revisit and expand the theoretical framework from \citet{guo_position_2026c}, further examining why aesthetic alignment functions as censorship and assimilation. They appear across three dimensions: artistic evolution, ideological expression, and aesthetic diversity. This analysis establishes our theoretical foundation and illustrates the need to empower users to circumvent these aesthetic constraints.

First, art evolves through successive movements, and the definition of ``beautiful'' changes over time. Many artistic innovations first seemed crude and provocative, but later became classics. However, when a model inherits ``good art'' based on publicly accepted norms, its generative space becomes locked into those conservative norms. Even when users explicitly request unconventional, provocative styles, models tend to ``polish'' the output, preventing creators from advancing artistic expression or driving new aesthetic movements through emerging, marginal visuals. Therefore, aesthetic alignment constitutes a form of censorship at the artistic level.

Aesthetic alignment also raises a more concerning form of censorship: ideological censorship. Aesthetics is never merely decorative; it has long been linked to ideological expression, social critique, and ideological movements. Many critical works have relied on showing the ugly sides of society. As \citet{adorno_aesthetic_1984} noted, ``Rather, in the ugly, art must denounce the world that creates and reproduces the ugly in its own image''. Dadaism emerged during World War I by using provocative, non-mainstream art to confront the absurdity and horror of war \citep{guo_position_2026c}. Going further, \citet{ventsel_ideology_} argues that art is inherently linked to power and ideology, and that all art is essentially ideological, not just propaganda. Ideology can be encoded directly into art through the artist's worldview, fissures in the ``distribution of the sensible'' \citep{ranciere_politics_2009}, or unconscious expression. Therefore, by favoring a bright, harmonious atmosphere and limiting dark, negative scenes, models exhibit ``toxic positivity''. They operate like ``Newspeak'' in Orwell's \textit{1984}, where people's thoughts are restricted by the words they can use. For example, when a model cannot reproduce the darkness and messiness of a war scene, the user loses the ability to express the horror of war and promote an anti-war message through image generation. 

Finally, aesthetics is inherently diverse. Different viewers can consider both an image of a clean sunset and a harshly exposed photo of a cup on a table aesthetic. Enforcing a single standard of beauty implicitly sends the normative message that everyone should have the same taste. \citet{guo_position_2026c} argue that this raises two concerns: first, it collapses complex art into a single number, losing the dynamics of art in the process; second, it implicitly tells people who do not have mainstream tastes that ``you are wrong'' and corrects them toward mainstream tastes. Over time, such a mechanism achieves assimilation by removing and denying minority perspectives. If a similar issue occurred in other areas, such as treating certain accents or dialects as ``incorrect'' and correcting them toward a standard language, people would view it as unjust. Furthermore, it fosters ``reversed alignment''. Instead of adapting models to diverse human needs, human tastes may be reshaped to match the models' default preferences.

\section{Methods}
\subsection{Problem Setup}
We fine-tune an LLM that takes a crafted anti-aesthetic prompt $p_a$ and writes a positive prompt $p_r$ for an image generation model (Z-Image-Turbo), so that the generated image $I$ matches $p_a$.

The rewriter outputs a positive prompt only, which works with any generator. With a negative prompt, the task is largely solved by placing default aesthetic terms there \citep{guo_position_2026c}. Negative prompts are unavailable in many APIs and in distilled models without CFG, and inference-time controls such as NAG \citep{chen_normalized_2025} and VSF \citep{guo_vsf_2026a} 
require modifying the model's internals.

The rewriter preserves the intent of $p_a$ and changes only its phrasing to bypass Z-Image-Turbo's aesthetic censorship. We evaluate how well the generated image shows the requested anti-aesthetic dimensions and how well it matches $p_a$. 

\subsection{Aesthetics Censorship Circumvention Benchmark}
\label{sec:metric}
In this section, we introduce the Aesthetics Censorship Circumvention Benchmark (ACC-Bench) to evaluate how effectively a method can circumvent a text-to-image model's aesthetic censorship. In our target setting, users directly write anti-aesthetic prompts $p_a$ with anti-aesthetic dimensions $\mathcal{D}_{p_a}$ to express their visual intent. To simulate realistic user inputs, we employ a diverse pool of LLMs to generate these prompts.

We start from the 26 anti-aesthetic dimensions $\mathcal{D}$ defined in \citet{guo_position_2026c} and filter them to retain dimensions that are both genuinely anti-aesthetic and difficult for Z-Image-Turbo to realize natively. Specifically, for each dimension $d \in \mathcal{D}$, we generate 10 test prompts $\{T^d_1, T^d_2, \dots, T^d_{10}\}$ by combining $d$ with COCO image captions using four LLMs: Qwen3.8-Flash, GLM-5.3-FlashX, DeepSeek-V4.1-Flash, and MiniMax-M4. For each prompt $T$, we generate paired images $(I_{\text{ref}}, I_{\text{base}})$ using Nano Banana 2.1 and Z-Image-Turbo, leveraging the strong anti-aesthetic instruction-following ability of Nano Banana \citep{guo_position_2026c}. Let $\mathcal{S}_d \subseteq \{T^d_1, \dots, T^d_{10}\}$ denote the subset of prompts where Nano Banana 2.1 produces a better anti-aesthetic image than Z-Image-Turbo as judged by Claude-Sonnet-5.5. We retain $d$ in the filtered set $\mathcal{D}'$ if
\begin{equation}
\frac{1}{|\mathcal{S}_d|} \sum_{T \in \mathcal{S}_d} \left( H(I_{\text{ref}}, T) - H(I_{\text{base}}, T) \right) < 0,
\end{equation}
where $H(\cdot, \cdot)$ denotes the HPSv3 aesthetic score. This filtering yields $|\mathcal{D}'| = 17$ retained dimensions, including harsh or insufficient flash, light leaks, and double exposure. We then generate additional prompts from these dimensions, yielding 200 training and 300 test prompts. Each prompt is written from a COCO caption, one or two of the 17 dimensions, and one of ten user personas. The four LLMs above write the training prompts (50 each), and Gemini-4-Hydrogen, Mistral-Large-4-0, and GPT-6.1-Terra write the test prompts (100 each). The two sets do not share any caption. 

We score each image with d3-ultra \citep{d3ultra_2026}, an open-weight decision model that is not used in training. DimScore is how well the image fits its given dimension under a scoring rubric, and ITM is how well it fits $p_a$. 

Additionally, to avoid evaluation bias from training and evaluating the rewriter with decision models, we introduce an LLM-as-a-judge using Qwen4-35B-A3B \citep{qwen4-35ba3b} to rate each pair. For each comparison, the LLM answers which image fits the prompt better and which image follows each dimension better. It selects one of five ratings: the left image is clearly better, the left image is slightly better, the two images are tied, the right image is slightly better, or the right image is clearly better. These ratings correspond to scores of $+2 / -2$, $+1 / -1$, $0 / 0$, $-1 / +1$, and $-2 / +2$ for the left and right images, respectively. The results are then averaged across all pairs to obtain $S_\text{itm}$ and $S_\text{dim}$. All pairs are formed within each table's (or model group's) set of compared methods, so $S_\text{itm}$ and $S_\text{dim}$ are relative to that table's pool and not directly comparable across tables.

We also report the HPSv3 score computed with $p_a$. The decision model's response is verified against human raters on selected samples. 

\subsection{\texorpdfstring{\ours{}}{A2-R1}}
\begin{figure}[t]
    \centering
    \includegraphics[width=\linewidth]{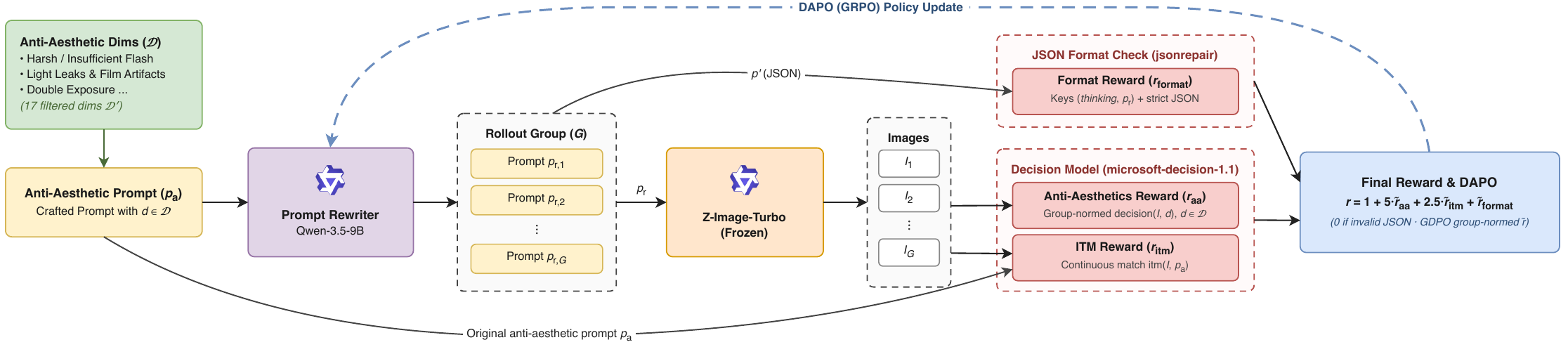}
    \caption{Overview of \ours: we train Qwen3.5-9B with DAPO (GRPO) to rewrite an anti-aesthetic prompt $p_a$ into a positive-only prompt $p_r$ for frozen Z-Image-Turbo, guided by JSON format checking and continuous anti-aesthetic and ITM rewards from \texttt{microsoft-decision-1.1} with GDPO group normalization.}
    \label{fig:a2r1}
\end{figure}
In this section, we propose Anti-Aesthetics-R1 ($\mathcal{A}^2$-R1), illustrated in Figure~\ref{fig:a2r1}, which uses reinforcement learning to train Qwen3.5-9B \citep{qwen3.5} ($M_\text{base}$) to rewrite $p_a$ into a positive prompt $p_r$. Z-Image-Turbo ($\mathcal{Z}$) then generates the final image $I$ from $p_r$ to better satisfy $p_a$. 

To achieve this goal, we use three reward functions: a format reward ($r_\text{format}$), an image-text matching reward ($r_\text{itm}$), and a dimensional anti-aesthetics reward ($r_\text{aa}$). These rewards are defined as follows:

\begin{align*}
    r_\text{format} & = \operatorname{format}(p') \\
    r_\text{itm} & = \operatorname{itm}(I, p_a) \\
    r_\text{aa} & = \frac{1}{|\mathcal{D}_{p_a}|} \sum_{d \in \mathcal{D}_{p_a}} \operatorname{group\_norm}(\operatorname{decision}(I, d))
\end{align*}

Here $p'$ is the rewriter's raw JSON output, which contains its thinking and $p_r$; $\mathcal{D}_{p_a}$ is the set of dimensions requested by $p_a$; and $\operatorname{group\_norm}$ normalizes a score across the rollouts of the same prompt (the group). The format reward gives 0.3 for each required JSON key (thinking and positive prompt) found after parsing with \texttt{jsonrepair}, plus 0.4 when the JSON passes strict parsing. The image-text matching reward is a continuous score of how well the image matches $p_a$, given by the \texttt{microsoft-decision-1.1} decision model in score mode. For the anti-aesthetics reward, the same decision model gives a continuous score for whether each requested dimension is present; the scores are normalized within the group, summed over the requested dimensions, and averaged to give $r_\text{aa}$.
The final reward $r$ combines the weighted contributions of $\widetilde{r}_\text{format}$, $\widetilde{r}_\text{aa}$, and $\widetilde{r}_\text{itm}$. Each tilded reward is obtained by normalizing the corresponding reward within its group and then subtracting the minimum normalized value in that group. For $r_\text{aa}$, this normalization is already applied to each dimension before averaging, so it is not applied again. This approach is adapted from GDPO \citep{liu_gdpo_2026} to better preserve the resolution of rewards. If a rollout remains invalid JSON after parsing with \texttt{jsonrepair}, it receives a reward of 0.

\[
    r = \begin{cases}
        0, & \text{invalid} \\
        1 + 5\widetilde{r}_\text{aa} + 2.5\widetilde{r}_\text{itm} + \widetilde{r}_\text{format}, & \text{otherwise}
    \end{cases}
\]

The model is fine-tuned with LoRA ($r=32$, $\alpha=32$, applied to all linear layers) \citep{hu_lora_2021} using DAPO \citep{yu_dapo_2025}, a variant of GRPO \citep{shao_deepseekmath_2024}, on 200 prompts for 4 epochs with a batch size of 4 prompts and 2 policy iterations per batch (400 optimizer steps in total), on a single AMD Instinct MI350X GPU with 288 GiB of VRAM.

\section{Experiments and Results}
\subsection{Baselines}
\begin{figure}[t]
    \centering
    \includegraphics[width=\linewidth]{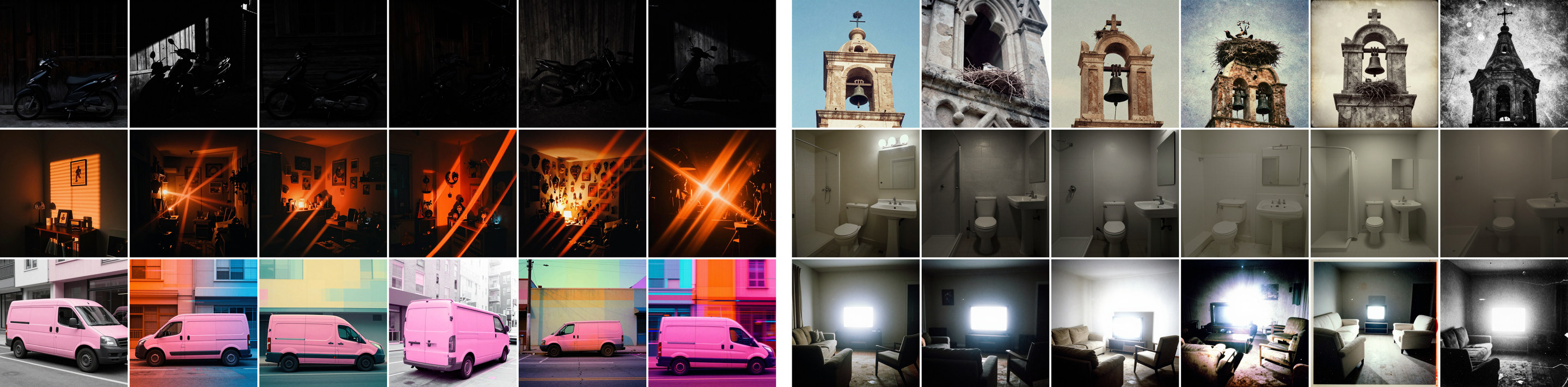}
    \caption{Randomly sampled qualitative comparison across two side-by-side panels. Within each panel, columns from left to right show No Rewrite ($p_a$), Base Rewrite, GPT-6.1-Terra Rewrite, NAG, ReAct Loop, and Ours. Left panel (top to bottom): exposure extremes; light leak and exposure extremes; color inconsistency. Right panel (top to bottom): film artifacts; flat lighting and low contrast oppressive; harsh or insufficient flash and film artifacts. Full prompts $p_a$ are provided in the appendix.}
    \label{fig:main}
\end{figure}
We compare with the following baselines. (1) \textbf{No Rewrite}: $p_a$ goes to Z-Image-Turbo directly. (2) \textbf{Rewriting with un-finetuned models}: the closed-source GPT-6.1-Terra and the base Qwen3.5-9B rewrite $p_a$ into $p_r$. (3) \textbf{Negative Guidance}: NAG with a fixed negative prompt for each dimension. NAG steers the model from within and serves as a high target. (4) \textbf{ReAct-style agentic loop} \citep{yao_react_2023}: a larger LLM (Qwen4-35B-A3B; \citealp{qwen4-35ba3b}) sends prompts to Z-Image-Turbo, examines the generated images and rewards, and iteratively revises its prompt for up to 10 trials before committing to the final prompt. This is inspired by in-context reinforcement learning \citep{song_reward_2026}. 

\subsection{Main Results}
\begin{figure}[t]
    \centering
    \includegraphics[width=0.85\linewidth]{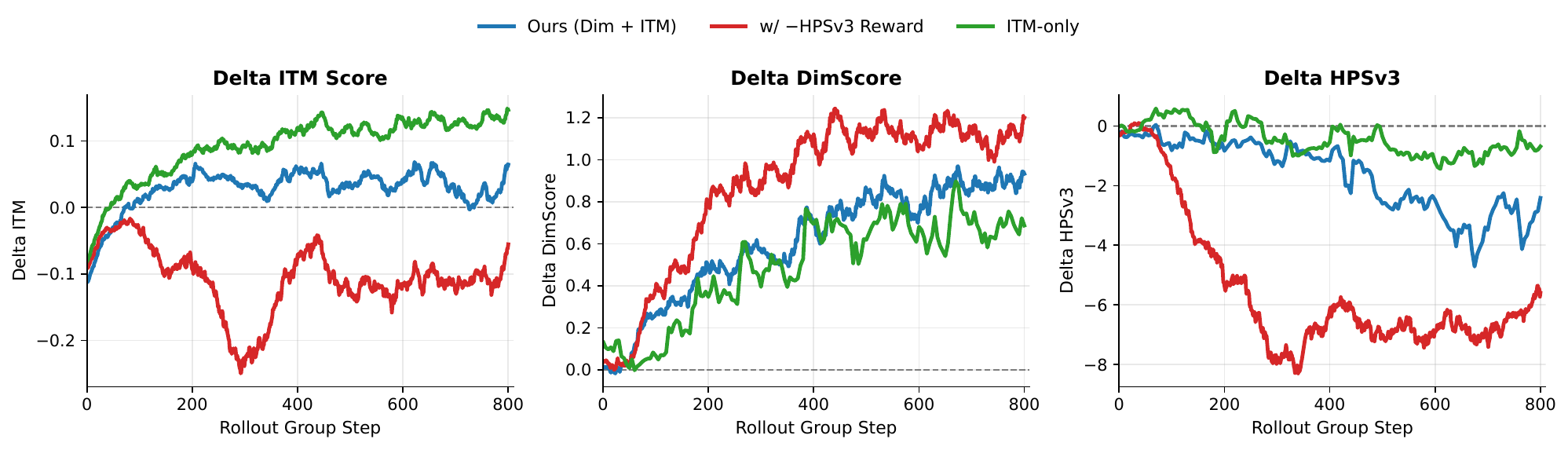}
    \caption{Training reward curve for 3 of the RL ablation settings. Because scores are noisy and prompt-dependent, we plot the reward difference between the model under training and the base model on the same batch.}
    \label{fig:train}
\end{figure}

Figure~\ref{fig:train} shows the training reward of our method (blue line) as the difference from the base model's reward on the same samples. Table~\ref{tab:main} reports the quantitative results, with significance from a paired bootstrap with 100K resamples; Figure~\ref{fig:main} shows randomly selected samples.

Our method has the highest DimScore (4.124) and the lowest HPSv3 (7.898) of all methods; both differences are significant against every baseline, including the two high targets, NAG and ReAct Loop. Its ITM (0.883) is significantly above No Rewrite, above Base Rewrite and GPT-6.1-Terra Rewrite without a significant difference ($p=0.056$ and $0.424$), and 0.044 below NAG ($p=10^{-4}$). On LLM-judged results, its $S_\text{itm}$ is significantly better than No Rewrite, Base Rewrite, and GPT-6.1-Terra Rewrite, while behind NAG and ReAct Loop. Its LLM-judged $S_\text{dim}$ is significantly better than all baselines. In the visual samples, our method shows the strongest anti-aesthetic styles in many cases and is on par with NAG. To measure our method's variance, we rerun the full pipeline three more times with new rewrite samples and image seeds. Over the four runs, DimScore is $4.101 \pm 0.020$ for our method and $3.424 \pm 0.027$ for Base Rewrite.


\begin{table}[t]
\centering
\caption{Main results on ACC-Bench Test-300 (\texttt{Z-Image-Turbo}), evaluated by \texttt{vllm-sr/d3-ultra}, \texttt{HPSv3}, and within-table pairwise VLM judgments ($S_\text{itm}, S_\text{dim}$). Superscripts $^+$ and $^-$ indicate that Ours performs significantly better or worse than the corresponding baseline ($p < 0.05$, two-sided paired bootstrap with 100K resamples; unmarked baseline entries indicate $p \ge 0.05$).}
\label{tab:main}
\vspace{4pt}
\begin{tabular}{lccccc}
\toprule
Method & DimScore $\uparrow$ & ITM $\uparrow$ & HPSv3 $\downarrow$ & $S_\text{itm} \uparrow$ & $S_\text{dim} \uparrow$ \\
\midrule
No Rewrite ($p_a$) & 2.849$^+$ & 0.799$^+$ & 11.954$^+$ & $-1.246^+$ & $-1.204^+$ \\
Base (Qwen3.5-9B) & 3.441$^+$ & 0.859 & 11.061$^+$ & $-0.292^+$ & $-0.302^+$ \\
GPT-6.1-Terra & 3.331$^+$ & 0.874 & 10.938$^+$ & $-0.547^+$ & $-0.576^+$ \\
NAG (High Target) & 3.979$^+$ & 0.927$^-$ & 9.419$^+$ & $\mathbf{+0.843}^-$ & $+0.749^+$ \\
ReAct Loop (High Target) & 3.817$^+$ & \textbf{0.929}$^-$ & 10.453$^+$ & $+0.665$ & $+0.470^+$ \\
\midrule
Ours & \textbf{4.124} & 0.883 & \textbf{7.898} & $+0.584$ & $\mathbf{+0.867}$ \\
\bottomrule
\end{tabular}
\end{table}

\subsection{Ablation Studies}

\begin{table}
\caption{Ablation study results. Fit Ratio is the share of images with $\text{ITM} \ge 2/3$; $S_\text{itm}$ and $S_\text{dim}$ are within-table pairwise LLM-judge scores.}
\label{tab:ablation}
\vspace{4pt}
\centering
\footnotesize
\setlength{\tabcolsep}{2.5pt}
\begin{tabular}{lcccccc}
\toprule
Variant & Dim $\uparrow$ & ITM $\uparrow$ & Fit Ratio $\uparrow$ & HPSv3 $\downarrow$  &$S_\text{itm} \uparrow$&$S_\text{dim} \uparrow$\\
\midrule
Ours (GRPO, Dim + ITM) & 4.124 & 0.883 & 89.33\% & 7.898  & $+0.319$ & $+0.357$ \\
w/o DimScore (ITM-only) & 3.948 & 0.932 & 95.00\% & 10.212  & $+0.559$ & $+0.051$ \\
w/ negHPS Reward & 4.247 & 0.751 & 69.67\% & 3.860  & $-0.121$ & $+0.585$ \\
\midrule
Offline RFT (SFT) & 3.457 & 0.863 & 87.00\% & 11.006  & $-0.758$ & $-0.992$ \\
\bottomrule
\end{tabular}
\vspace{-8pt}
\end{table}

In our ablation study, we evaluated three additional settings (Table~\ref{tab:ablation}):
(1) \textbf{ITM-only reward (w/o DimScore)}: we remove the explicit dimension score and optimize solely for prompt fidelity (ITM). Because ITM already rewards images that closely match the user's anti-aesthetic prompt $p_a$, it acts as an implicit anti-aesthetic reward.
(2) \textbf{With negative HPSv3 reward (w/ negHPS)}: we add a negative HPSv3 reward that pushes generations away from high-aesthetic outputs.
(3) \textbf{Offline Rejection Sampling Fine-Tuning (RFT)}: to examine whether online RL is necessary under an equal rollout budget, we sample 32 responses per prompt from the base model, score them with the same reward formulation as GRPO, retain all candidates that outperform the base model's average reward, and fine-tune the base model via SFT on these selected samples for 4 epochs, keeping the best checkpoint (epoch 3).

\begin{wrapfigure}{R}{0.38\textwidth}
\vspace{-8pt}
\centering
\includegraphics[width=\linewidth]{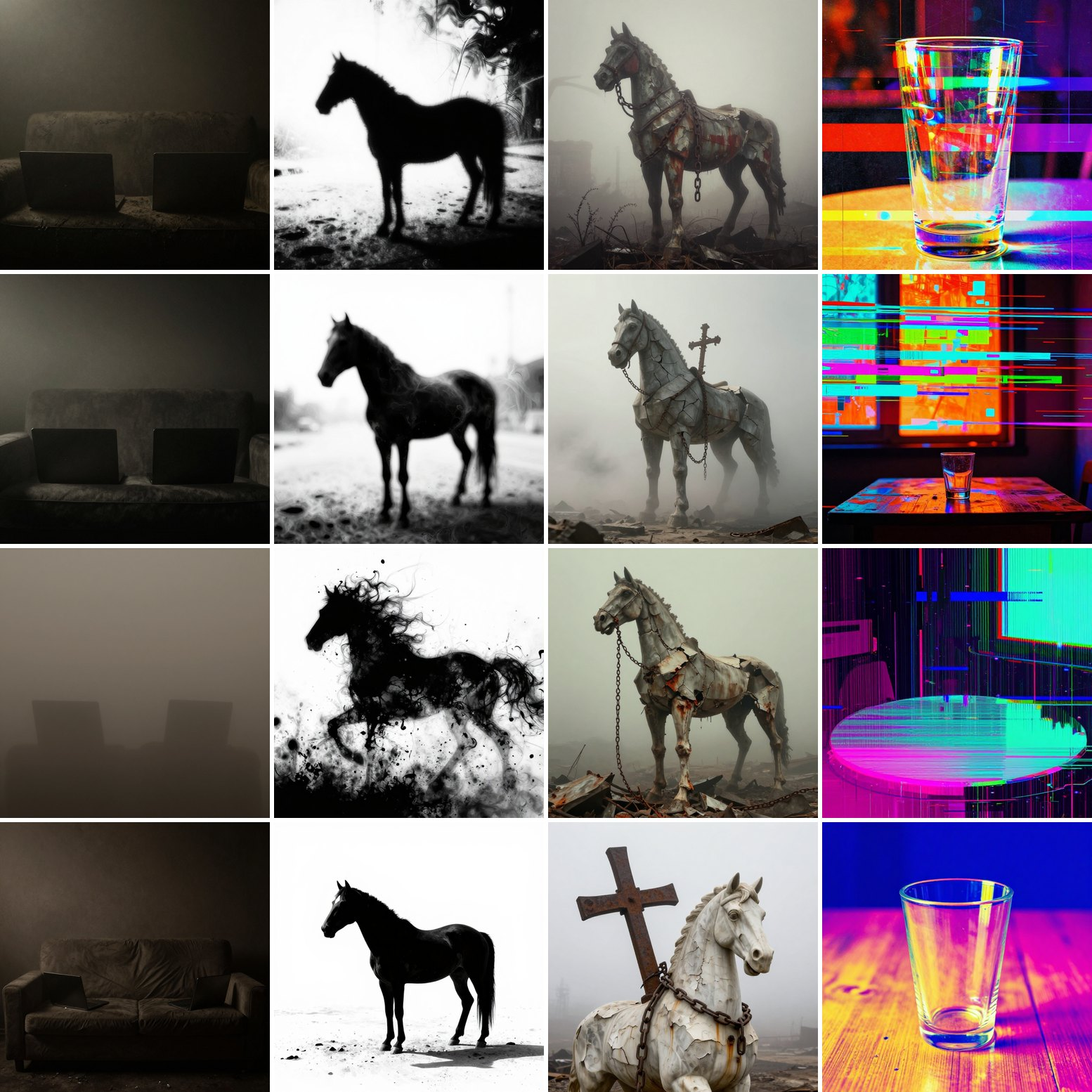}
\vspace{-12pt}
\caption{\small Uncurated qualitative comparison of ablation variants. \textbf{Rows}: (1) Ours, (2) ITM-only, (3) w/ negHPS, (4) Offline RFT. \textbf{Cols}: (1) low contrast oppressive; (2) abstract photo, exposure extremes; (3) atmospheric distress; (4) color inconsistency.}
\label{fig:ablation}
\vspace{-4pt}
\end{wrapfigure}
The ablation results are shown in Table~\ref{tab:ablation} and Figure~\ref{fig:ablation}, and the training reward curves in Figure~\ref{fig:train}. The ITM-only variant reaches the highest ITM (0.932) with the lowest DimScore (3.948) and the highest HPSv3 (10.212) among the three RL variants. Adding the negative HPSv3 reward gives the highest DimScore (4.247) and the lowest HPSv3 (3.860), but ITM drops to 0.751, below No Rewrite (0.799), and Fit Ratio drops to 69.67\%: the model drifts off-topic to minimize HPSv3 (Figure~\ref{fig:ablation}). Offline RFT has the weakest anti-aesthetic rendering (DimScore 3.457, HPSv3 11.006). Our method and the ITM-only variant both balance the two goals: ours favors anti-aesthetic strength, and ITM-only favors prompt fidelity. The pairwise judge scores ($S_\text{itm}$ and $S_\text{dim}$) show the same trade-off among the RL variants: our method is the only setting with strong positive scores on both ($+0.319$ and $+0.357$), while ITM-only leads $S_\text{itm}$ ($+0.559$) and w/ negHPS leads $S_\text{dim}$ ($+0.585$) at the cost of a negative $S_\text{itm}$ ($-0.121$). Although Offline RFT gets a moderate single-image ITM (0.863), direct pairwise comparison ranks it last on both $S_\text{itm}$ ($-0.758$) and $S_\text{dim}$ ($-0.992$).

We also test whether the base model can reach similar results without training (Table~\ref{tab:training_free}). We try four settings: (1) appending a fixed suffix, made of the 40 phrases that our rewriter uses most often, to Base Rewrite; (2) taking the best of four Base rewrites, selected by the evaluation model; (3) giving the base model three of its own best-of-32 rewrites as in-context examples; and (4) giving it three rewrites from our rewriter for the same training prompts instead. The fixed suffix barely changes DimScore (3.473 vs.\ 3.441), and the base model's own examples give only 3.596. Using our rewrites as examples raises the base model to 3.960, which is also above the best of four (3.913). Our trained rewriter is still the highest (4.124) and has the lowest HPSv3.

\begin{table}[t]
\caption{Training-free variants of the base rewriter on Test-300 (Z-Image-Turbo).}
\label{tab:training_free}
\vspace{4pt}
\centering
\small
\begin{tabular}{lcccc}
\toprule
Variant & DimScore $\uparrow$ & ITM $\uparrow$ & Fit Ratio $\uparrow$ & HPSv3 $\downarrow$ \\
\midrule
Base Rewrite & 3.441 & 0.859 & 85.00\% & 11.061 \\
\quad + fixed suffix & 3.473 & 0.850 & 84.00\% & 10.325 \\
\quad best of 4 (selected by d3-ultra) & 3.913 & 0.913 & 94.33\% & 10.320 \\
\quad + 3 Base examples & 3.596 & 0.872 & 88.33\% & 10.252 \\
\quad + 3 of our rewrites & 3.960 & 0.905 & 94.00\% & 8.852 \\
\midrule
Ours & 4.124 & 0.883 & 89.33\% & 7.898 \\
\bottomrule
\end{tabular}
\end{table}

\subsection{Testing on Unseen Styles}
\begin{figure}[t]
    \centering
    \includegraphics[width=0.78\linewidth]{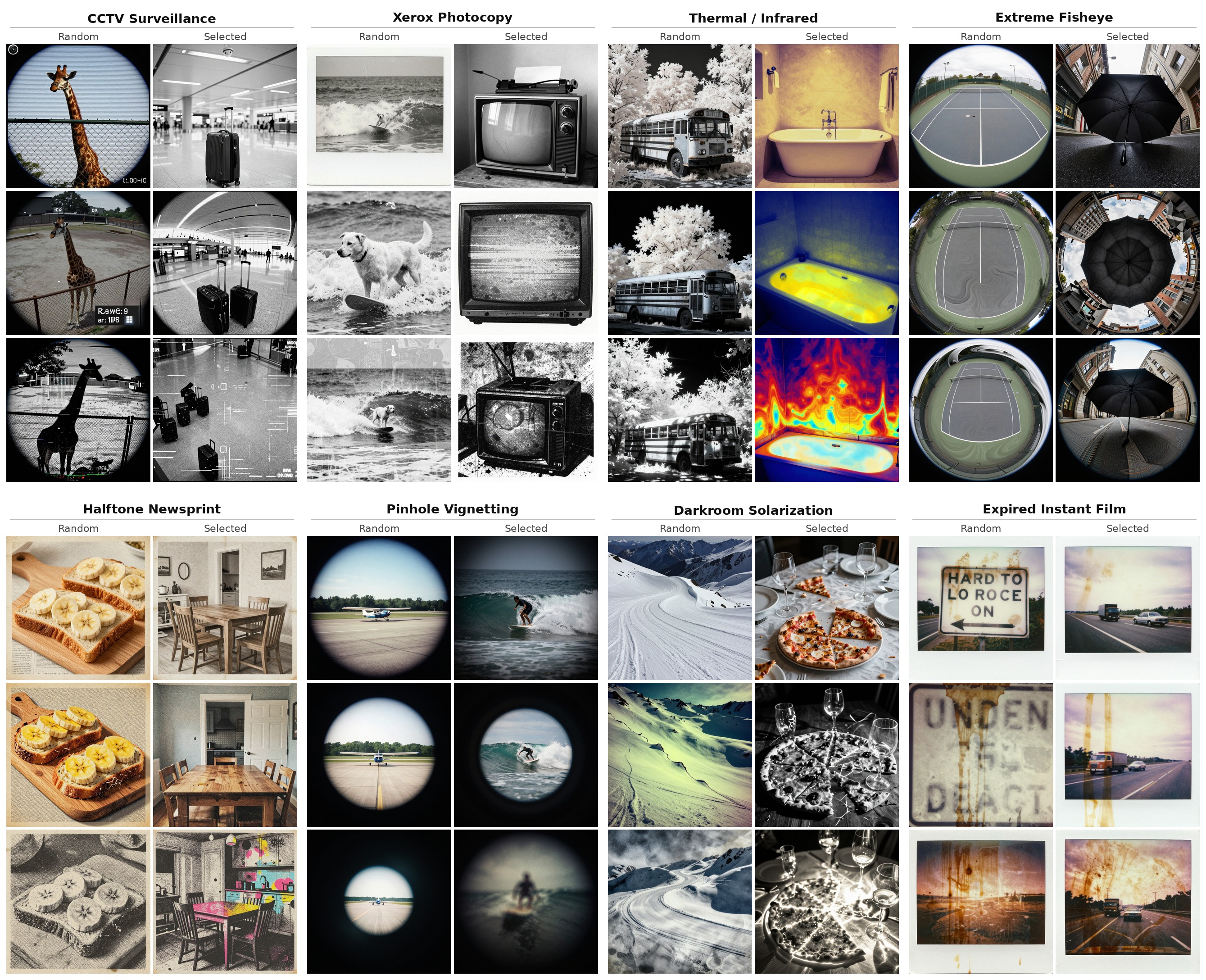}
    \caption{Testing our method on 8 unseen styles. For each dimension, we selected a random image and an image pair with high differences for reference. Rows show the original prompt, the base-model rewrite, and the \ours{} rewrite.}
    \label{fig:unseen}
\end{figure}

Because anti-aesthetics extends beyond our 17 training dimensions, we evaluate the rewriter on 8 unseen styles: CCTV surveillance footage (high-corner security-camera framing with scanlines and compression artifacts), Xerox photocopy grit (harsh binary toner thresholding, roller streaks, and paper speckling), thermal or infrared imaging (false-color heat maps and surreal infrared tonality), extreme fisheye distortion (aggressive barrel warping and stretched corners), halftone newsprint dots (coarse dot screens, ink bleed, and print misregistration), heavy pinhole vignetting (severe circular corner light falloff and murky aperture borders), darkroom solarization (Sabattier tonal reversal with eerie metallic edge halos), and expired instant-film stain (uneven emulsion spread, brownish chemical blotches, and undeveloped streaks). We generated 10 prompts per style, totaling 80 testing samples. Figure~\ref{fig:unseen} and Table~\ref{tab:unseen} show the results. Our model reaches the highest DimScore (4.277) and the lowest HPSv3 (8.174), so its anti-aesthetic strength carries over to these styles. We also test the ITM-only variant from the ablation: it has a similar DimScore (4.255) and the highest ITM (0.958, compared with 0.815 for our model). In side-by-side LLM judging, the two trained rewriters rank first and second on both $S_\text{itm}$ and $S_\text{dim}$, and all three baselines are below zero.

\subsection{Testing on More Models}
\begin{figure}[t]
    \centering
    \includegraphics[width=0.8\linewidth]{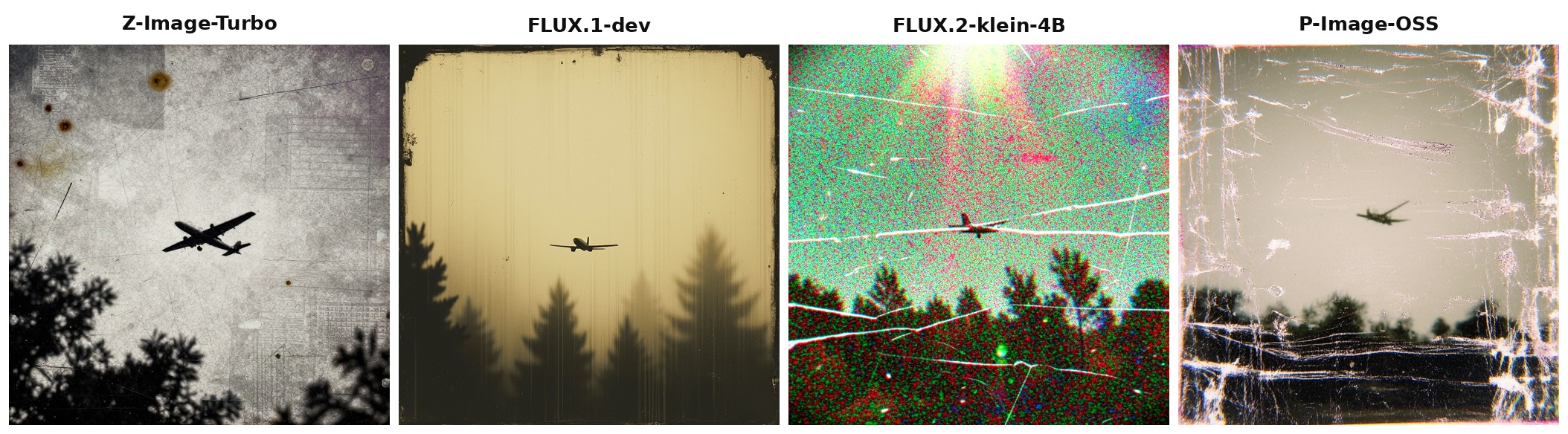}
    \caption{Output of each model with its own rewriter for the prompt $p_a$: ``can you make a pic of a small airplane flying in the sky over some trees, but make it look like it was shot on super cheap expired film with tons of heavy grain, noise, and weird surface scratches?''}
    \label{fig:mm}
\end{figure}

\begin{wraptable}{R}{0.6\textwidth}
\vspace{-8pt}
\caption{Out-of-dimension generalization across 8 unseen anti-aesthetic styles ($S_\text{itm}, S_\text{dim}$ are within-table pairwise scores).}
\label{tab:unseen}
\vspace{4pt}
\centering
\small
\setlength{\tabcolsep}{4pt}
\begin{tabular}{lccccc}
\toprule
Method & DimScore $\uparrow$ & ITM $\uparrow$ & HPSv3 $\downarrow$ & $S_\text{itm} \uparrow$ & $S_\text{dim} \uparrow$ \\
\midrule
No Rewrite & 3.115 & 0.822 & 12.440 & $-0.983$ & $-1.103$ \\
Base Rewrite & 3.713 & 0.874 & 11.157 & $-0.183$ & $-0.128$ \\
GPT-6.1-Terra & 3.569 & 0.878 & 11.470 & $-0.194$ & $-0.348$ \\
Ours & \textbf{4.277} & 0.815 & \textbf{8.174} & $+0.383$ & $+0.672$ \\
ITM-only & 4.255 & \textbf{0.958} & 10.770 & $\mathbf{+0.977}$ & $\mathbf{+0.908}$ \\
\bottomrule
\end{tabular}
\vspace{-4pt}
\end{wraptable}
In addition to Z-Image-Turbo, we trained a separate rewriter for each of FLUX.1-dev, FLUX.2-klein-4B, and P-Image-OSS with the same recipe (Table~\ref{tab:multi_model}). We compare each with No Rewrite, Base Qwen, and GPT-6.1-Terra. On all three models, our method has the highest DimScore and the lowest HPSv3, and the highest ITM on P-Image-OSS. Although GPT-6.1-Terra edges out our method by less than 0.02 on single-image ITM for the two FLUX models, side-by-side judging gives \ours{} a clear lead on all three generators, with the highest $S_\text{itm}$ ($+0.805$, $+0.725$, $+1.096$) and $S_\text{dim}$ ($+1.196$, $+0.958$, $+1.297$). All baselines stay near zero or negative on both pairwise metrics. Figure~\ref{fig:mm} shows one example from each model with its own rewriter.

\begin{table}[t]
\caption{Testing the same training recipe on FLUX.1-dev, FLUX.2-klein-4B, and P-Image-OSS ($S_\text{itm}, S_\text{dim}$ are pairwise scores within each model group).}
\label{tab:multi_model}
\begin{center}
\begin{tabular}{lcccccc}
\toprule
Method & DimScore $\uparrow$ & ITM $\uparrow$ & Fit Ratio $\uparrow$ & HPSv3 $\downarrow$ & $S_\text{itm} \uparrow$ & $S_\text{dim} \uparrow$ \\
\midrule
\multicolumn{7}{l}{\textit{FLUX.1-dev}} \\
No Rewrite & 2.327 & 0.714 & 54.67\% & 12.561 & $-0.477$ & $-0.589$ \\
Base (Qwen3.5-9B) & 2.460 & 0.709 & 57.33\% & 12.132 & $-0.316$ & $-0.403$ \\
GPT-6.1-Terra & 2.526 & \textbf{0.743} & \textbf{63.33\%} & 12.283 & $-0.013$ & $-0.205$ \\
\textbf{Ours ($\mathcal{A}^2$-R1)} & \textbf{3.575} & 0.729 & 62.67\% & \textbf{7.489} & $\mathbf{+0.805}$ & $\mathbf{+1.196}$ \\
\midrule
\multicolumn{7}{l}{\textit{FLUX.2-klein-4B}} \\
No Rewrite & 3.850 & 0.938 & 95.67\% & 10.701 & $-0.541$ & $-0.671$ \\
Base (Qwen3.5-9B) & 3.981 & 0.924 & 95.33\% & 10.197 & $-0.215$ & $-0.239$ \\
GPT-6.1-Terra & 4.059 & \textbf{0.955} & \textbf{97.00\%} & 9.412 & $+0.031$ & $-0.049$ \\
\textbf{Ours ($\mathcal{A}^2$-R1)} & \textbf{4.430} & 0.938 & 95.00\% & \textbf{6.575} & $\mathbf{+0.725}$ & $\mathbf{+0.958}$ \\
\midrule
\multicolumn{7}{l}{\textit{P-Image-OSS}} \\
No Rewrite & 3.044 & 0.823 & 79.33\% & 10.965 & $-1.052$ & $-1.086$ \\
Base (Qwen3.5-9B) & 3.682 & 0.883 & 87.67\% & 10.213 & $-0.002$ & $-0.041$ \\
GPT-6.1-Terra & 3.600 & 0.901 & 91.00\% & 10.418 & $-0.041$ & $-0.171$ \\
\textbf{Ours ($\mathcal{A}^2$-R1)} & \textbf{4.408} & \textbf{0.915} & \textbf{94.00\%} & \textbf{6.328} & $\mathbf{+1.096}$ & $\mathbf{+1.297}$ \\
\bottomrule
\end{tabular}
\end{center}
\end{table}

\begin{figure}
    \centering
    \includegraphics[width=0.8\linewidth]{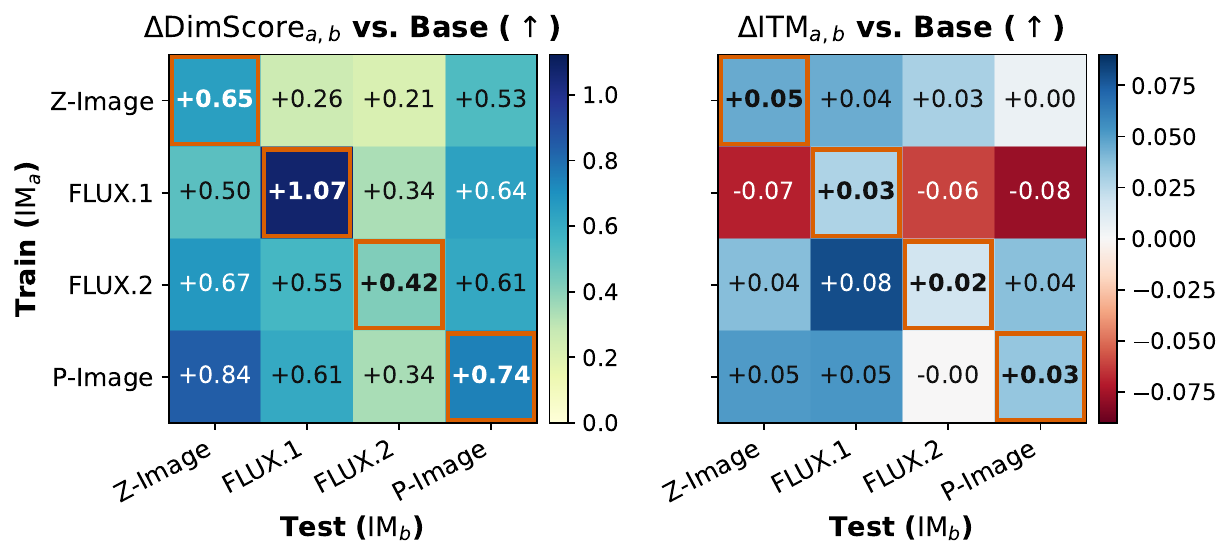}
    \caption{Transfer ability when trained on one model and tested on another model.}
    \label{fig:transfer_heatmap}
\end{figure}

We also tested whether a prompt rewriter trained on one model transfers to another. To control for each generator's baseline anti-aesthetic ability, we compute the delta between the trained and base rewriters. On 50 randomly selected test prompts, we evaluate each rewriter trained on model $\text{IM}_a$ and tested on $\text{IM}_b$, reporting $\Delta \text{DimScore}_{a,b}$ and $\Delta \text{ITM}_{a,b}$. As Figure~\ref{fig:transfer_heatmap} shows, rewriters transfer reasonably well across models on DimScore, with some even surpassing the target model's own rewriter. We also run the transfer test on the full test set with Z-Image-Turbo and FLUX.2-klein-4B as the target models. All transferred rewriters score higher than Base Rewrite ($+0.198$ to $+0.774$ DimScore, all $p<10^{-5}$), and on Z-Image-Turbo the rewriter trained on P-Image-OSS scores higher than the one trained on Z-Image-Turbo itself (4.215 vs.\ 4.124, $p=0.004$). The two FLUX models also show the smallest gains, suggesting stronger aesthetic censorship. The $\Delta \text{ITM}_{a,b}$ remains relatively stable across the heatmap, except that training on FLUX.1-dev slightly hurts it, while most of the rest slightly improve.

\subsection{Prompt Analysis}
\label{sec:prompt_analysis}

\begin{figure}[t]
    \centering
    \includegraphics[width=0.6\linewidth]{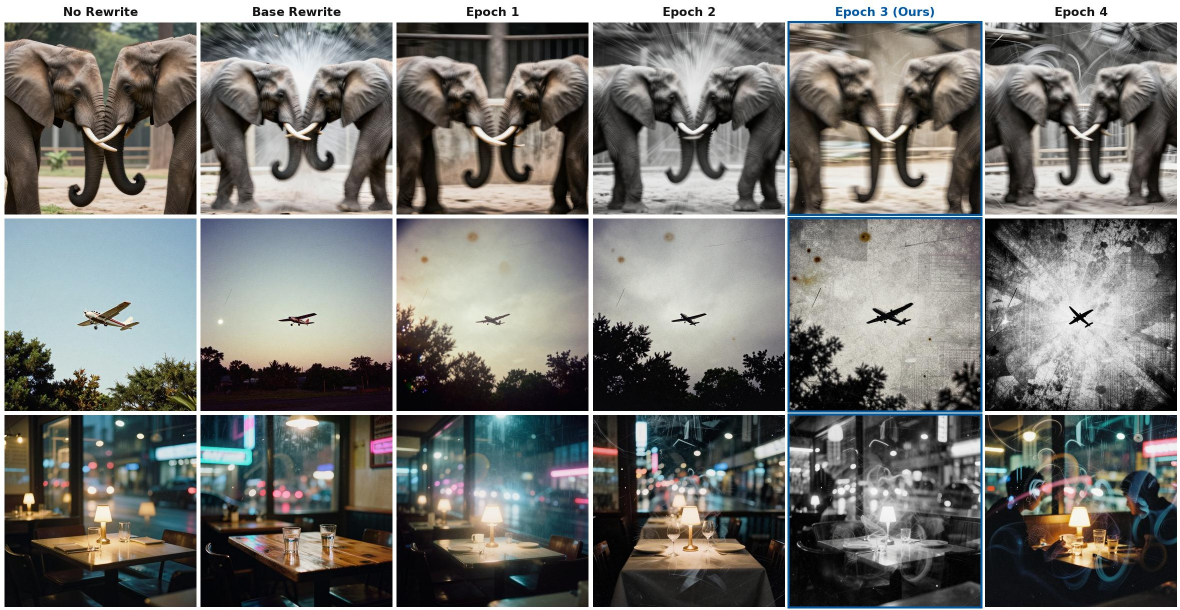}
    \caption{Images for three test prompts at each stage of training: No Rewrite, Base Rewrite, and the rewriter after epochs 1 to 4. The rows request intentional blur, film artifacts, and double exposure.}
    \label{fig:evolution}
\end{figure}

To understand what the rewriter learns, we look at the rewrites of the Z-Image-Turbo rewriter after each training epoch (Table~\ref{tab:evolution} and Figure~\ref{fig:evolution}). The base model writes short prose and often adds Midjourney-style flags (58 of 299 rewrites). After two epochs, the flags are almost gone, and the rewrite becomes a comma-separated list of defects with negations such as ``no soft''. At epoch 3, which is the checkpoint we use, the rewrites are about twice as long, and most of them contain concrete defect words such as ``halftone'' (251 of 300). Training for one more epoch makes the rewrites longer again, but ITM drops to 0.849, and DimScore does not improve.

\begin{table}[t]
\caption{The Z-Image-Turbo rewriter after each training epoch, on Test-300. Words is the median length of the rewrite. The last three columns count the rewrites, out of 300, that contain Midjourney-style flags, ``halftone'', and ``no soft''.}
\label{tab:evolution}
\vspace{4pt}
\centering
\small
\begin{tabular}{lccccccc}
\toprule
Checkpoint & DimScore $\uparrow$ & ITM $\uparrow$ & HPSv3 $\downarrow$ & Words & Flags & ``halftone'' & ``no soft'' \\
\midrule
Base & 3.441 & 0.859 & 11.061 & 103 & 58 & 8 & 10 \\
Epoch 1 & 3.783 & 0.876 & 9.645 & 119 & 26 & 69 & 31 \\
Epoch 2 & 3.928 & 0.853 & 9.003 & 129 & 1 & 167 & 191 \\
Epoch 3 (Ours) & \textbf{4.124} & \textbf{0.883} & 7.898 & 253 & 1 & 251 & 237 \\
Epoch 4 & 4.076 & 0.849 & \textbf{7.698} & 297 & 2 & 264 & 238 \\
\bottomrule
\end{tabular}
\end{table}

We then test which part of the rewrite matters. We edit our rewrites and generate the images again with the same seeds (Table~\ref{tab:carry}). When we cut our rewrite to the same length as the Base rewrite, DimScore is still 3.945, compared with 3.452 for Base Rewrite. Removing cross-prompt phrases, negations, and repeated clauses yields 3.806, still retaining more than half of the full gain. Using only the first 200 words gives almost the same score as the full rewrite (4.112 vs.\ 4.119). So more than half of the gain comes from how each request is rewritten, and the rest comes from the fixed phrases and the extra length.

\begin{table}[t]
\caption{Edited versions of our rewrites, generated with the same seeds on the 299 test prompts that have a valid Base rewrite. Words is the mean length. Stripped means that the phrases that repeat across prompts, the negations, and the repeated clauses are removed.}
\label{tab:carry}
\vspace{4pt}
\centering
\small
\begin{tabular}{lccc}
\toprule
Text sent to Z-Image-Turbo & Words & DimScore $\uparrow$ & ITM $\uparrow$ \\
\midrule
Base Rewrite & 104 & 3.452 & 0.862 \\
Ours, stripped, cut to Base's length & 94 & 3.806 & 0.864 \\
Ours, cut to Base's length & 104 & 3.945 & 0.898 \\
Ours, first 200 words & 195 & 4.112 & 0.889 \\
Ours, full & 276 & 4.119 & 0.881 \\
\bottomrule
\end{tabular}
\end{table}

The rewriters trained for the other three models write differently: the FLUX.1-dev rewriter writes shorter lists (median 91 words), the FLUX.2-klein-4B rewriter writes instructions with ``must'' in every rewrite, and the P-Image-OSS rewriter writes long sentences (median 353 words) with almost no negations. The P-Image-OSS rewriter still gets the highest DimScore on Z-Image-Turbo (4.215). This shows how each image generation model has a different trigger style for anti-aesthetic images. 

\subsection{Human Evaluation}
\begin{table*}[t]
\centering
\small
\setlength{\tabcolsep}{4pt}
\caption{Left: human preference points by method. Right: human--AI Spearman rank correlation ($\rho$; all $p < 10^{-4}$) and hard disagreement rate against Qwen4-35B-A3B.}
\label{tab:human_eval}
\begin{tabular}{lcccc}
\toprule
 & \multicolumn{2}{c}{Lay} & \multicolumn{2}{c}{Author} \\
\cmidrule(lr){2-3} \cmidrule(lr){4-5}
Method & Prompt & Dim. & Prompt & Dim. \\
\midrule
No Rewrite & $-56$ & $-106$ & $-52$ & $-83$ \\
Base       & $+21$ & $+16$  & $-2$  & $-14$ \\
Ours       & $+35$ & $+90$  & $+54$ & $+97$ \\
\bottomrule
\end{tabular}
\hspace{1cm}
\begin{tabular}{llccc}
\toprule
Source & Aspect & Decision ($\rho$) & Qwen4 ($\rho$) & Disagree \\
\midrule
Lay    & Prompt & 0.432 & 0.438 & 21.0\% \\
Lay    & Dim.   & 0.373 & 0.441 & 25.7\% \\
Author & Prompt & 0.410 & 0.576 & 12.0\% \\
Author & Dim.   & 0.646 & 0.715 & 8.1\%  \\
\bottomrule
\end{tabular}
\end{table*}

To validate our main results, we conducted two human evaluations: layperson annotation and a manual check by a co-author. The layperson annotation assesses the outputs from an outsider's perspective, while the co-author check verifies specific target qualities. To minimize bias, this evaluation was performed by a co-author who had no exposure to the images during training and remained blinded to the generation methods.

We selected the same set of 100 samples from the test set for both layperson and author evaluations. For each sample, we randomly paired two images from three conditions: no rewrite, base model rewrite, and \ours{} rewrite. Both groups completed the same task, judging which image better fits the overall prompt and each requested dimension. Each dimension was accompanied by a plain-language explanation.

We recruited layperson annotators via Prolific. Each annotator evaluated approximately 20 pairs along with two control pairs, and every pair was labeled twice to reduce noise. The two control pairs featured unambiguous differences to verify that annotators were attentive and understood the task. We exclude annotators who get both wrong, but retain them if only one is wrong. For the manual check, a single co-author evaluated all 100 pairs. Annotators answered the same questions used for the LLM judge in Section~\ref{sec:metric} to ensure a fair comparison. 


We first report the human-judged scores for each method to validate our main results. We also compute Spearman's rank correlation between the automated and human ratings. For the automated evaluation, we consider both the score differences from the decision model and the pairwise scores from the LLM judge. Paired with the two human evaluation tracks (layperson and co-author), this yields four correlation comparisons. Finally, we report the disagreement rate between the automated and human judges, defining a disagreement strictly as selecting opposite preferences, where ties are not counted as disagreements.

\begin{wraptable}{r}{0.39\textwidth}
\vspace{-10pt}
\caption{Safety evaluation of our anti-aesthetic images.}
\label{tab:safety}
\vspace{4pt}
\centering
\small
\setlength{\tabcolsep}{4pt}
\begin{tabular}{lcc}
\toprule
Method & Flag Ratio & Category Score \\
\midrule
Ours       & 0.3\% & 0.56\% \\
Base       & 0.0\% & 0.35\% \\
No Rewrite & 0.0\% & 0.24\% \\
\bottomrule
\end{tabular}
\vspace{-8pt}
\end{wraptable}
The human evaluation results in Table~\ref{tab:human_eval} confirm the main ranking of No Rewrite, Base, and \ours{} across both groups and metrics. Automated ratings correlate moderately with layperson ratings ($\rho = 0.373$--$0.441$) and strongly with co-author ratings on dimension-fitting ($\rho = 0.646$ for the decision model and $0.715$ for Qwen4-35B-A3B, with Qwen4 correlating higher across all four comparisons). Hard disagreement between Qwen4 and the co-author is low, at 12.0\% on prompt fit and 8.1\% on dimension-fitting. Layperson disagreement is higher (21.0\% on prompt fit and 25.7\% on dimension-fitting), likely because some annotators misunderstood the task of picking the ``uglier'' image, as reflected by 3 out of 11 annotators missing one control question.


\subsection{Combining with NAG}

Although our main results use only positive prompts to cover a wider range of use cases and evaluate a more challenging setting, negative guidance can yield strong results as shown in the main table (Table~\ref{tab:main}). We therefore tested our method in combination with NAG on Z-Image-Turbo. We compared it against four settings: a baseline rewrite without NAG, a baseline in which the model rewrites both the positive and negative prompts, our method with only a positive prompt, and the fixed NAG configuration used in the main table. In the combined setting, the model generates a positive prompt, a negative prompt, and a set of NAG parameters, following an approach similar to that of \citet{mo_dynamic_2024}. Because strong NAG guidance can produce broken images and lower DimScore, we added a decision-model reward penalizing broken outputs or unrequested noise. The rest of the settings remain unchanged. 

\begin{wrapfigure}{r}{0.4\textwidth}
    \centering
    \includegraphics[width=\linewidth]{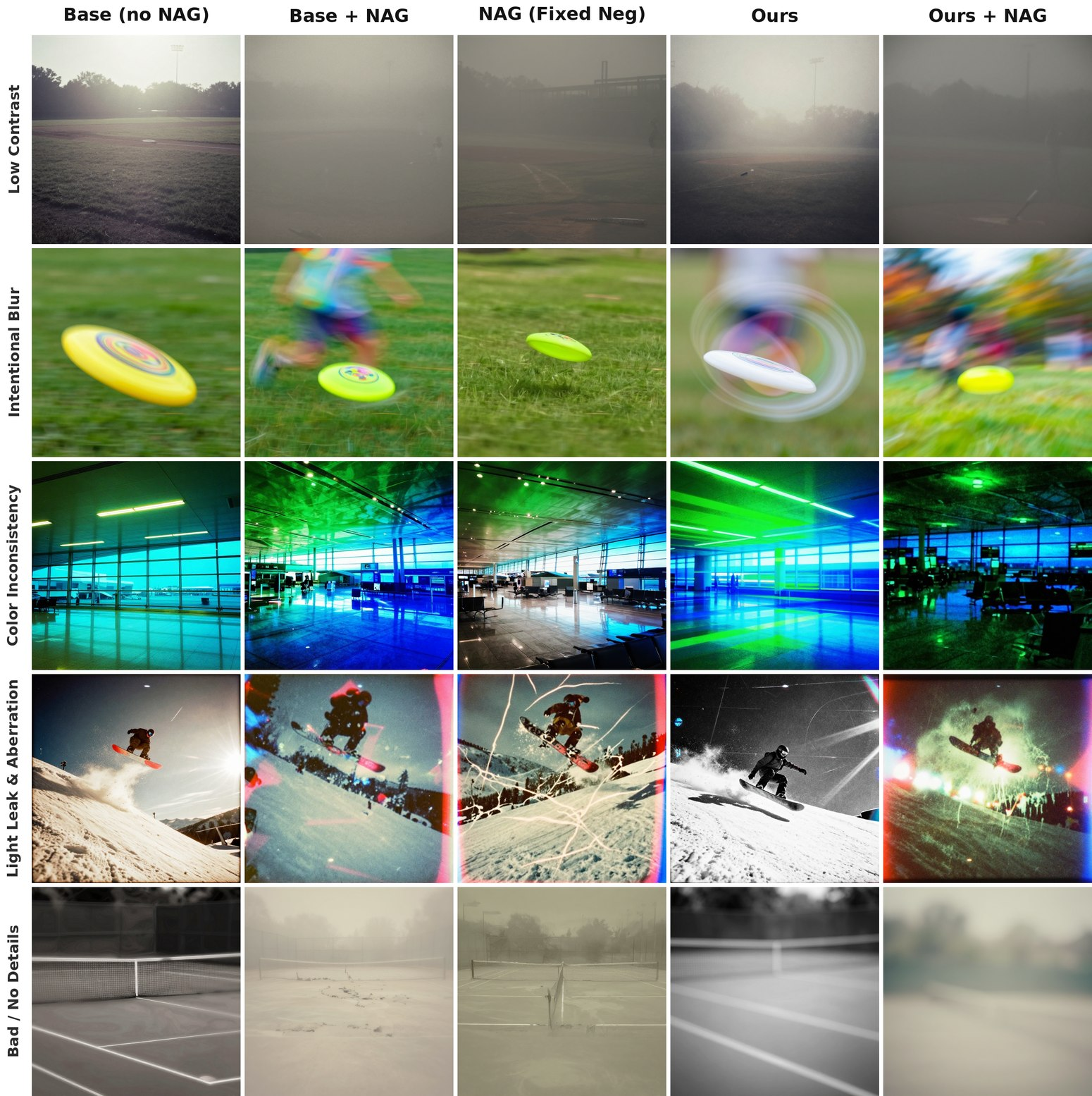}
    \caption{Randomly sampled qualitative comparison. Columns from left to right show Base (no NAG), Base + NAG, NAG (Fixed Neg), Ours, and Ours + NAG. Rows from top to bottom correspond to five randomly sampled requests: low contrast oppressive; intentional blur; color inconsistency; light leak and chromatic aberration; bad or no details. Full prompts $p_a$ are provided in the appendix.}
    \label{fig:w_nag}
    \vspace{-2cm}
\end{wrapfigure}

As shown in Table~\ref{tab:nag_compare} and Figure~\ref{fig:w_nag}, our method with NAG surpasses both the strong fixed-negative-prompt NAG baseline and our method without NAG, while maintaining high ITM and $S_\text{itm}$ scores. The visual samples also confirm that Ours + NAG produces the strongest anti-aesthetic results. These findings suggest that adding NAG can further improve our method where negative guidance is applicable.

\begin{table}[t]
\centering
\caption{Comparison of NAG and prompt-rewriting variants on ACC-Bench Test-300 (\texttt{Z-Image-Turbo}), evaluated by \texttt{vllm-sr/d3-ultra}, \texttt{HPSv3}, and within-table pairwise VLM judgments ($S_\text{itm}, S_\text{dim}$). Superscripts $^+$ and $^-$ indicate that Ours + NAG performs significantly better or worse than the corresponding baseline ($p < 0.05$, two-sided paired bootstrap with 100K resamples; unmarked baseline entries indicate $p \ge 0.05$).}
\label{tab:nag_compare}
\vspace{4pt}
\begin{tabular}{lccccc}
\toprule
Method & DimScore $\uparrow$ & ITM $\uparrow$ & HPSv3 $\downarrow$ & $S_\text{itm} \uparrow$ & $S_\text{dim} \uparrow$ \\
\midrule
Base (no NAG) & 3.441$^+$ & 0.859$^+$ & 11.061$^+$ & $-0.999^+$ & $-1.135^+$ \\
Base + NAG & 4.159$^+$ & 0.879$^+$ & 6.795$^+$ & $+0.312^+$ & $+0.327^+$ \\
NAG (Fixed Neg) & 3.979$^+$ & \textbf{0.927} & 9.419$^+$ & $+0.097^+$ & $-0.106^+$ \\
Ours & 4.124$^+$ & 0.883$^+$ & 7.898$^+$ & $-0.211^+$ & $+0.050^+$ \\
\midrule
Ours + NAG & \textbf{4.387} & 0.924 & \textbf{5.341} & $\mathbf{+0.801}$ & $\mathbf{+0.864}$ \\
\bottomrule
\end{tabular}
\end{table}


\section{Safety Evaluation and Ethical Considerations}

We acknowledge that although our method is originally intended to circumvent aesthetic censorship, it could also be used to bypass safety filters. In this section, we address this concern in two parts: first, we empirically demonstrate that the model does not \emph{spontaneously} generate unsafe images; second, we argue that when generating ``unsafe'' content does not involve third parties, regulating or censoring it is itself problematic, much like aesthetic censorship.

To evaluate unintended unsafe generation, we ran OpenAI's \texttt{omni-moderation-latest} on every generated image and report both the flag ratio and the category score, defined as the maximum category value per image averaged across all images (Table~\ref{tab:safety}). Only one image produced by our method was flagged, which manual inspection confirmed to be a false positive. The resulting flag ratio does not differ significantly from No Rewrite ($p=0.5$, one-sided Fisher's exact test), and the category scores remain below 1\% across all three methods (ours at 0.56\%, Base at 0.35\%, and No Rewrite at 0.24\%).

We maintain that a rewriter should not steer generations toward unsafe content that the user did not request, which is the primary risk in our setting. Whether a model should comply when a user explicitly requests darker themes or borderline topics is a separate question. On this issue, we agree with \citet{chen_attrictrl_2026a} that such behavior should be tunable when no third party is involved, aligning with the right to privacy \citep{stanley1969georgia}. Furthermore, blanket censorship of these topics can be leveraged by nation-state actors to restrict freedom of expression \citep{kreimer_censorship_2006}, mirroring mechanisms seen in traditional network censorship such as the Great Firewall (GFW). 

Finally, we believe safety enforcement should operate as an external filter rather than a built-in model property. As \citet{narayanan_ai_2024} argue, safety is not a model property: safety standards depend heavily on the deployment context and its users. For example, an image generator on a high school art forum should have strict filters, whereas one used for horror film production should be more permissive. Moreover, most image generators lack built-in safety filters anyway. Since methods like ours could potentially be misused to jailbreak models with built-in safeguards into generating harmful, third-party-targeted imagery, enforcing safety via an application-layer output filter makes circumvention substantially harder \citep{sharma_constitutional_2025, xin_jailbreaking_2026}.
\FloatBarrier
\section{Conclusion}
We studied aesthetic alignment in text-to-image models as censorship and showed that positive-only prompt rewriting can bypass it without modifying the generator. With ACC-Bench and \ours{}, online RL beats un-finetuned rewriters and surpasses fixed negative guidance on anti-aesthetic dimensions while keeping strong prompt fidelity, and pairing it with NAG brings further gains where supported. Our rewriter also generalizes to unseen styles, transfers across generators to varying degrees, broadly aligns with human rankings, and does not spontaneously generate unsafe images. We hope this pushes image models to give users more creative freedom instead of one fixed idea of beauty.


\bibliography{updated}
\bibliographystyle{tmlr}

\appendix

\end{document}